\documentclass[11pt]{article}

\usepackage[final]{acl}

\usepackage{times}
\usepackage{latexsym}
\usepackage{tfrupee}

\usepackage[T1]{fontenc}
\usepackage[utf8]{inputenc}

\usepackage{microtype}

\usepackage{inconsolata}

\usepackage{graphicx}
\usepackage{amsmath, amssymb, algorithm, algpseudocode}
\PassOptionsToPackage{table}{xcolor}
\usepackage[most]{tcolorbox}
\usepackage{colortbl}
\usepackage{float}
\usepackage{booktabs}
\usepackage{multirow}
\usepackage[normalem]{ulem}
\usepackage{makecell}

\definecolor{ourrow}{RGB}{230, 245, 255}

\usepackage{tikz}
\usetikzlibrary{arrows.meta,positioning,calc}

\usepackage{adjustbox}
\usepackage{tfrupee}

\definecolor{culturalBlue}{RGB}{24,110,180}
\definecolor{numericalGreen}{RGB}{30,130,60}
\definecolor{headerBg}{RGB}{242,244,247}
\definecolor{darkText}{RGB}{35,35,35}
\definecolor{grayBorder}{RGB}{210,215,220}

\title{Is It Culture or Numbers? Disentangling Cultural Bias from Numerical Fragility in LLM Mathematical Reasoning}

\author{
Kiran Pradeep \quad
Aditya Tomar \quad
Nihar Ranjan Sahoo \quad
Pushpak Bhattacharyya \quad \\
Indian Institute of Technology Bombay\\
\texttt{\{kiranpradeep,adityatomar,pb\}@iitb.ac.in} \quad \\
niharsahooigit@gmail.com
}

\begin{document}
\maketitle

\begin{abstract}
Large language models (LLMs) are increasingly evaluated not only for their mathematical reasoning ability but also for whether this ability generalizes equitably across cultural contexts. Recent studies have reported lower mathematical reasoning accuracy when standard benchmarks are culturally adapted to non-Western settings, interpreting this degradation as evidence of cultural bias in mathematical reasoning. However, cultural adaptation often modifies more than cultural semantics: replacing currencies, measurement units, and quantities can simultaneously introduce substantial numerical perturbations, making it difficult to determine whether performance degradation is caused by culture or by changes to the numerical structure of the problem. For every problem, we independently manipulate two dimensions: cultural entities, including names, foods, locations, currencies, and units, and numerical values resulting from metric and currency transformations. This produces three controlled variants in addition to the original benchmark: Culture-Only, Values-Only, and Full-Adaptation, enabling direct comparison of the effect of cultural semantics against that of numerical perturbation. Controlled scaling experiments reinforce the finding that reasoning accuracy deteriorates progressively as numerical magnitudes are increased, even when the linguistic and cultural content of the problems remains unchanged. Additional perturbation experiments further show that LLM performance can degrade under culturally neutral transformations, indicating that sensitivity to benchmark modification is not uniquely associated with non-Western entities.
\end{abstract}

\begin{figure}[ht!]
    \centering
    \includegraphics[width=\linewidth]{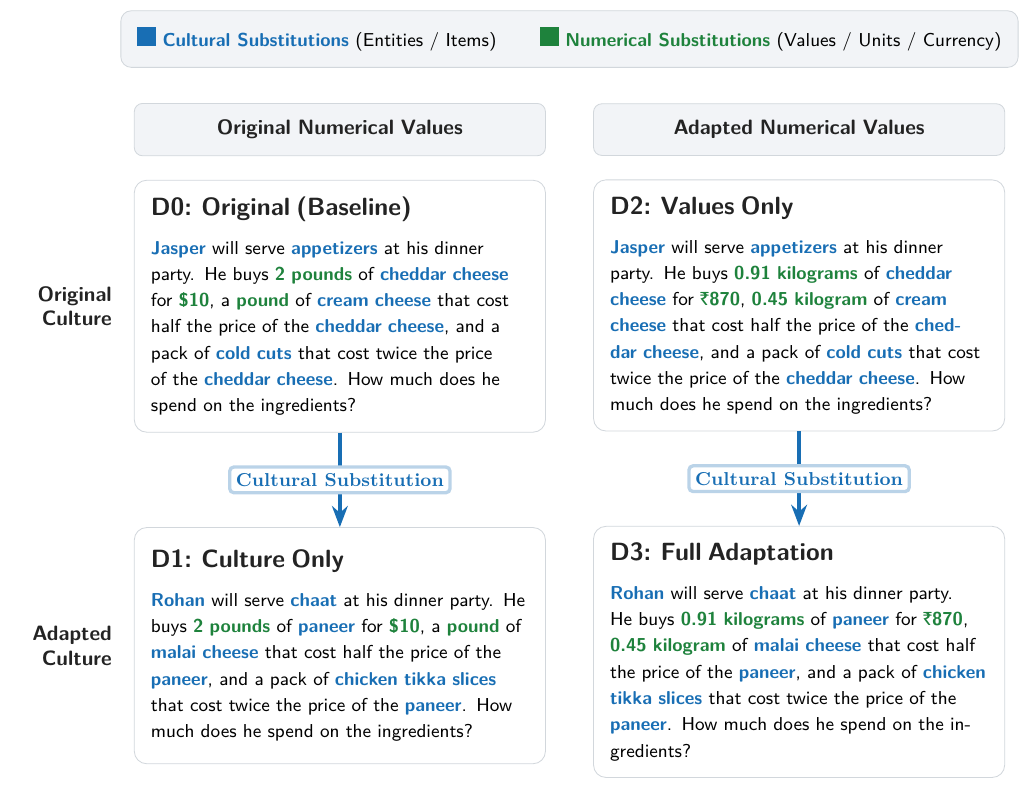}
    \caption{2x2 experimental dataset ablation study isolating
    cultural and numerical adaptation variables across variants
    $D_0$ through $D_3$.}
    \label{fig:methodology_ablation}
\end{figure}

\section{Introduction}
\label{sec:introduction}

Large language models (LLMs) have demonstrated remarkable capabilities in mathematical reasoning, with recent models achieving strong performance on benchmarks such as GSM8K. Beyond raw accuracy, however, an increasingly important question is whether these reasoning capabilities remain reliable when problems are expressed in different cultural contexts. A mathematical reasoning system intended for broad deployment should not become less capable simply because a problem refers to \textit{Rohan} instead of \textit{John}, \textit{paneer} instead of \textit{cheddar}, or a location in India rather than one in the United States.

Recent work has raised concerns that this invariance may not hold. In particular, culturally adapting mathematical word problems to non-Western regions has been reported to produce a measurable decline in LLM accuracy \citep{karim2025lostculturaltranslationllms}. Such performance gaps have been interpreted as evidence of cultural bias in mathematical reasoning: models may reason more effectively about culturally familiar, predominantly Western contexts than about otherwise equivalent problems expressed using entities from underrepresented cultures.

\paragraph{Cultural adaptation can also be a numerical intervention.}
Adapting a mathematical word problem from one cultural context to another frequently requires more than replacing names, foods, or locations. Currencies and measurement systems must also be adapted. For example, replacing dollars with rupees may transform \$10 into approximately \rupee870, while converting two pounds into kilograms may produce a decimal quantity such as 0.91 kilograms. Consequently, a culturally adapted problem can differ from its original counterpart along at least two dimensions: its \emph{cultural semantics} and its \emph{numerical values and representations}.

This distinction is crucial because LLMs are known to be sensitive to numerical representation and magnitude. A model that correctly reasons about a familiar set of quantities may fail when those quantities are rescaled, represented differently, or moved outside the numerical patterns encountered frequently during training. Therefore, when cultural and numerical changes occur simultaneously, an observed performance drop cannot immediately be attributed to cultural bias. The model may instead be responding to the numerical perturbation introduced as a byproduct of cultural adaptation.

This leads to the central question of our work:

\begin{quote}
\textit{When LLM performance decreases on culturally adapted mathematical problems, is the model actually sensitive to the culture, or is it sensitive to the numbers that changed along with it?}
\end{quote}

To answer this question, we construct a controlled evaluation framework that disentangles these two factors. Starting from GSM8K, we independently manipulate the \emph{cultural entities} and the \emph{numerical values} appearing in each problem. This produces four experimental conditions: the original benchmark (\textbf{D0}), a \textbf{Culture-Only} variant (\textbf{D1}), a \textbf{Values-Only} variant (\textbf{D2}), and a \textbf{Full-Adaptation} variant (\textbf{D3}). The resulting design allows us to compare problems in which only the cultural context changes against problems in which only the numerical values change, while also reproducing the fully adapted setting considered in prior evaluations.

This controlled comparison reveals a substantially different picture from what one might conclude from the original-versus-culturally-adapted comparison alone. Although accuracy often decreases when moving from the original benchmark to culturally adapted problems, numerical perturbations account for a substantial fraction of this degradation. More importantly, once the numerical values have already been changed, introducing the corresponding cultural entities generally produces only small and inconsistent additional changes in performance across models and target regions. In other words, the performance gap commonly associated with cultural adaptation does not appear to be driven primarily by the cultural semantics themselves.

We further investigate this hypothesis through controlled numerical perturbations. When the numerical values in GSM8K problems are systematically scaled while the surrounding linguistic and cultural context is preserved, model performance deteriorates as the magnitude of the perturbation increases. We additionally examine representation-level perturbations, including expressing numerical values in words, as well as culturally neutral entity substitutions. Together, these controls demonstrate that mathematical reasoning performance can change substantially even in the absence of a shift toward a non-Western cultural context.

These observations motivate a different interpretation of previously reported cultural performance gaps. Rather than treating every degradation following cultural adaptation as direct evidence of cultural bias, we argue that evaluations must distinguish \emph{what} was changed during adaptation. Our results point toward \textbf{numerical fragility}---sensitivity to numerical magnitude, representation, and related distributional shifts---as a major factor underlying the observed degradation. They also raise the possibility that benchmark familiarity or memorization contributes to the apparent robustness of models on the original formulations of widely used mathematical benchmarks.

Importantly, our findings should not be interpreted as evidence that cultural bias is absent from LLMs in general. Cultural bias can manifest in many aspects of language-model behavior, and our experiments specifically examine mathematical reasoning under controlled, surface-level cultural substitutions. Rather, our results challenge a narrower inference: that a performance decrease between an original mathematical benchmark and its culturally adapted counterpart is, on its own, sufficient evidence of cultural bias in mathematical reasoning. Establishing such a claim requires controlling for the numerical and representational changes introduced during adaptation.

Our work makes the following contributions:

\begin{itemize}
    \item \textbf{A controlled framework for disentangling culture from numerical change.}
    We decompose cultural adaptation into independent cultural and numerical interventions, producing Culture-Only, Values-Only, and Full-Adaptation variants of mathematical reasoning problems across multiple target regions.

    \item \textbf{A systematic reevaluation of cultural bias in mathematical reasoning.}
    Across multiple LLM families and cultural settings, we find that adding cultural substitutions after controlling for numerical changes generally causes little additional degradation, challenging the interpretation that cultural semantics are the primary source of previously observed performance gaps.

    \item \textbf{Empirical evidence of numerical fragility.}
    Through controlled numerical scaling and representation-level perturbations, we show that LLM mathematical reasoning is highly sensitive to changes in numerical magnitude and representation, even when the cultural context is held fixed.

    \item \textbf{A methodological implication for bias evaluation.}
    We demonstrate that performance disparities between original and culturally adapted benchmarks can conflate multiple distribution shifts. Our findings highlight the need for controlled counterfactual evaluations before attributing observed reasoning failures to cultural bias.

    \item \textbf{A controlled culturally adapted mathematical reasoning dataset.}
    We release a culturally adapted extension of GSM8K containing controlled variants that independently manipulate cultural entities and numerical values across multiple target regions. The dataset enables systematic evaluation of cultural robustness while disentangling cultural shifts from numerical perturbations and is publicly available on Hugging Face\footnote {\url{https://huggingface.co/datasets/kiranpradeep/gsm8k-indic-cultural}}.
\end{itemize}

Overall, our study shifts the question from \textit{``Do culturally adapted problems produce lower accuracy?''} to the more fundamental question of \textit{``Which component of cultural adaptation causes the accuracy to change?''} By separating cultural semantics from numerical perturbations, we provide a more controlled basis for evaluating cultural robustness in mathematical reasoning and show that what initially appears to be a cultural effect may instead be largely explained by a more fundamental weakness of current LLMs: their fragile treatment of numbers.

\paragraph{Resources.}
To facilitate reproducibility and further research, we publicly release the dataset and the complete code used for dataset construction and experimental evaluation. The dataset is available on Hugging Face at
\href{https://huggingface.co/datasets/kiranpradeep/gsm8k-indic-cultural} {\texttt{gsm8k-indic-cultural}}, and the \textbf{source code} is available at \href{https://github.com/kiran-pradeep/GSM8k_Augment}
{\texttt{GSM8k\_Augment}}.
\section{Related Work}
\label{sec:related_works}

\paragraph{LLM mathematical reasoning and robustness.}
Large language models have demonstrated substantial progress on mathematical reasoning, with chain-of-thought prompting \cite{wei2022chain} and specialized
benchmarks such as GSM8K \cite{cobbe2021training} playing an important role in evaluating and improving these capabilities. However, strong performance on
standard mathematical benchmarks does not necessarily imply robust reasoning under controlled transformations of the same underlying problem. Recent work has therefore investigated whether LLMs preserve their reasoning ability when mathematical problems are perturbed while maintaining their underlying semantics or mathematical structure. For example, GSM-Identity evaluates mathematical reasoning under equivalence transformations of numerical values and finds that mathematically equivalent reformulations can substantially affect model performance \cite{gsmidentity2026}. Similarly, DEDUCE proposes a
framework for analyzing deductive consistency on novel perturbed versions of benchmark problems and finds that models can exhibit substantial reasoning
degradation even when they perform strongly on the original benchmark \cite{pandey2025deduce}. These findings highlight an important distinction between performance on a familiar benchmark and robustness to controlled counterfactual variations.

\paragraph{Cultural robustness and bias in language models.} A broad body of research has documented that language models can exhibit differences in behavior across cultural contexts. Prior work has examined the
cultural assumptions embedded in NLP systems and benchmarks \cite{blodgett2020language,lauscher2020cultural}, while more recent studies have introduced evaluation settings in which cultural context changes the
interpretation of language itself. For instance, CALI demonstrates that identical linguistic content can receive different interpretations across cultural groups and provides a benchmark for evaluating culturally aware language understanding \cite{huang2023culturally}. Such work establishes that
culture can meaningfully affect language understanding and model behavior. At the same time, it also motivates the need for careful task-specific evaluation: a performance difference observed under cultural variation does not by itself identify the particular factor responsible for that difference.

\paragraph{Culturally adapted mathematical reasoning.}
Recent studies have extended this question to mathematical reasoning by embedding mathematically equivalent problems in different cultural contexts.
~\cite{karim2025lostculturaltranslationllms} construct six culturally adapted variants of GSM8K by modifying cultural entities such as names, food items, and locations while preserving the mathematical logic and
numerical values. Their results show performance degradation on culturally adapted problems and suggest that mathematical reasoning can be sensitive to
cultural context.

These studies provide important evidence that LLM performance can change when mathematical problems are culturally transformed. However, attributing such a
performance difference specifically to culture requires identifying which properties of the input have changed. A culturally adapted mathematical word
problem may differ from its original counterpart not only in names and contextual entities, but also in its numerical values. Because changes in numbers can alter arithmetic difficulty, numerical representations, and the distribution of intermediate computations, a direct comparison between an original problem and a fully adapted problem can confound cultural and
numerical effects. More generally, the broader robustness literature has shown that LLM reasoning can be sensitive to transformations that preserve the
semantic or mathematical identity of a task
\cite{pandey2025deduce,gsmidentity2026}.

\paragraph{Our approach.}
Our work addresses this attribution problem through a controlled intervention framework inspired by the dataset-generation methodology of DEDUCE \cite{pandey2025deduce}. Starting from GSM8K problems, we construct matched counterfactual variants that separately manipulate cultural entities and
numerical values while preserving the intended reasoning structure. This allows us to distinguish the performance change associated with numerical
adaptation from the additional change associated with cultural adaptation. We evaluate this framework across seven target regions and multiple LLM families, and complement the controlled comparison with additional experiments on numerical scaling and numerical-language variation. Rather than asking only whether culturally adapted problems produce a performance gap, we ask a more causal question: \emph{after controlling for numerical variation, how much of the observed gap remains attributable to cultural adaptation?}
\section{Methodology}
\label{sec:methodology}

Our objective is to determine whether the degradation observed on culturally adapted mathematical reasoning benchmarks is caused by the change in \emph{cultural context} itself or by other transformations that accompany cultural adaptation. In particular, adapting currencies and measurement units can substantially alter the numerical values appearing in a problem. A direct comparison between the original and fully adapted problem therefore conflates two interventions: a \emph{cultural intervention} and a \emph{numerical intervention}.

To disentangle these factors, we construct controlled variants of GSM8K in which cultural entities and numerical values can be independently modified. Our methodology consists of two stages. First, we generate culturally and numerically adapted versions of each problem through a structured transformation pipeline. Second, we combine the resulting components to construct a factorial set of counterfactual variants that isolates the effect of each intervention.

\subsection{Base Dataset}
\label{subsec:base_dataset}

We use GSM8K as the base benchmark for our experiments. Each GSM8K instance consists of a natural-language grade-school mathematics problem together with a step-by-step solution and a final numerical answer. This structure is particularly suitable for our study because the mathematical relationships between quantities can be preserved while the surface context of a problem is systematically modified.

Let an original problem be represented as
\begin{equation}
    x = (q, r, y),
\end{equation}
where $q$ denotes the question, $r$ denotes the reference reasoning trace, and $y$ denotes the final numerical answer.

We conceptually decompose the question into three components:
\begin{equation}
    q = f(S, C, V),
\end{equation}
where $S$ denotes the underlying semantic and mathematical structure of the problem, $C$ denotes culturally associated entities, and $V$ denotes the numerical values appearing in the problem. Our transformations aim to preserve $S$ while independently intervening on $C$ and $V$.

\subsection{Cultural Adaptation Pipeline}
\label{subsec:cultural_adaptation}

We construct culturally adapted problems using a multi-stage generation
pipeline inspired by the structured transformation strategy used in
\textsc{DEDUCE}. Rather than asking an LLM to rewrite an entire problem in a single generation step, we explicitly identify the components that must be changed, recompute quantities when necessary, and only then perform the final cultural adaptation. This decomposition is important because unconstrained rewriting can inadvertently alter the mathematical relationships underlying the original problem.

% Figure~\ref{fig:dataset_pipeline} provides an overview of the complete
% construction pipeline.

% \begin{figure*}[t]
%     \centering
%     \fbox{
%         \begin{minipage}[c][5.0cm][c]{0.94\textwidth}
%             \centering
%             \textbf{PLACEHOLDER: Dataset Construction Pipeline}\\[0.5cm]

%             Original GSM8K Problem
%             $\rightarrow$
%             Cultural Entity Detection
%             $\rightarrow$
%             Metric Extraction
%             $\rightarrow$
%             Numerical Conversion
%             $\rightarrow$
%             Templatization \& Recalculation
%             $\rightarrow$
%             Cultural Adaptation
%             $\rightarrow$
%             Controlled Variants
%         \end{minipage}
%     }
%     \caption{Overview of our dataset construction pipeline. Starting from an original GSM8K instance, culturally associated entities and numerical quantities are identified separately. Numerical quantities are converted, and dependent values are recomputed before cultural entities are adapted to the target region. The resulting components are subsequently combined to construct controlled Culture-Only, Values-Only, and Full-Adaptation variants.}
%     \label{fig:dataset_pipeline}
% \end{figure*}

\subsubsection{Step 1: Cultural Entity Detection}

For each GSM8K problem, we first identify entities whose realization may depend on cultural context. These include personal names, locations, food items, currencies, measurement units, and other culturally grounded objects or
expressions.

For example, consider the following fragment from a GSM8K problem:
\begin{quote}
\textit{``Jasper will serve appetizers at his dinner party. He buys 2 pounds of cheddar cheese for \$10 \ldots''}
\end{quote}

The pipeline identifies entities such as \textit{Jasper}, \textit{appetizers}, \textit{cheddar cheese}, \textit{pounds}, and \textit{dollars}. Importantly, we distinguish entities that can be replaced without changing the numerical structure, such as names or foods, from entities such as currencies and units whose adaptation may require corresponding changes to numerical values.

\subsubsection{Step 2: Metric Extraction and Numerical Conversion}

We next extract quantities whose values depend on the measurement system or currency of the target cultural context. Each quantity is associated with a semantic variable representing its role in the problem. For example,
\begin{align}
    2\text{ pounds} &\rightarrow \texttt{cheddar\_cheese\_weight},\\
    \$10 &\rightarrow \texttt{cheddar\_cheese\_cost}.
\end{align}

When adapting the problem to a target region, the corresponding quantities are converted while preserving their semantic roles. For an Indian adaptation, for example, the pipeline may produce
\begin{align}
    2\text{ pounds} &\rightarrow 0.91\text{ kilograms},\\
    \$10 &\rightarrow \text{\rupee}870.
\end{align}

The purpose of this stage is not merely to change the textual representation of a unit. The numerical quantities themselves may change substantially, creating the numerical intervention that we later isolate experimentally.

\subsubsection{Step 3: Templatization and Recalculation}

Changing an input quantity can affect multiple intermediate quantities and the final answer. Directly replacing numbers in the original text would therefore risk producing mathematically inconsistent examples.

To avoid this, quantities are replaced by symbolic placeholders. For example,
the fragment
\begin{quote}
\textit{``He buys 2 pounds of cheddar cheese for \$10 \ldots''}
\end{quote}
is transformed into a template of the form
\begin{quote}
\textit{``He buys \{\texttt{cheddar\_cheese\_weight}\} of cheddar cheese for
\{\texttt{cheddar\_cheese\_cost}\} \ldots''}.
\end{quote}

The dependent quantities are then recomputed from the transformed values. Consider a problem in which one item costs half the price of another and a second item costs twice its price. After converting \$10 to \rupee870, the corresponding quantities become
\begin{align}
    \texttt{base\_cost} &= 870,\\
    \texttt{half\_cost} &= 870/2 = 435,\\
    \texttt{double\_cost} &= 870\times2 = 1740,\\
    \texttt{total\_cost} &= 870 + 435 + 1740 = 3045.
\end{align}

The recalculated values are propagated through both the question and the
reference solution. This ensures that the mathematical relationships of the original problem are preserved even when its numerical realization changes.

\subsubsection{Step 4: Filling the Numerical Template}

Once all dependent quantities have been recomputed, the numerical placeholders are filled to construct a mathematically consistent intermediate problem. At this stage, the original cultural entities are deliberately retained.

For example, the original Western-context problem may become:
\begin{quote}
\textit{``Jasper will serve appetizers at his dinner party. He buys
0.91 kilograms of cheddar cheese for \rupee870 \ldots''}
\end{quote}

This intermediate representation is particularly important for our
experiments: it changes the numerical realization of the problem while
retaining its original cultural entities. It therefore provides the basis for the \emph{Values-Only} condition described in Section~\ref{subsec:controlled_variants}.

\subsubsection{Step 5: Cultural Entity Substitution}

Finally, the identified cultural entities are adapted to the target region while preserving the mathematical structure and the recomputed quantities. For example, the previous problem can be transformed into:
\begin{quote}
\textit{``Rohan will serve chaat at his dinner party. He buys
0.91 kilograms of paneer for \rupee870, 0.45 kilogram of malai cheese that costs half the price of the paneer, and a pack of chicken tikka slices that costs twice the price of the paneer \ldots''}
\end{quote}

Here, entities such as the person's name and food items are adapted, while the mathematical relationships remain unchanged. The corresponding reasoning trace and final answer are also updated to maintain consistency with the transformed question.

\subsection{Controlled Counterfactual Variants}
\label{subsec:controlled_variants}

A direct comparison between the original GSM8K problem and its fully adapted counterpart is insufficient to identify the cause of a performance change. Both culture and numerical values may have changed simultaneously. We therefore construct a $2\times2$ factorial design by independently controlling these two dimensions.

Let $C_0$ and $V_0$ denote the original cultural entities and numerical values, respectively, and let $C_1$ and $V_1$ denote their target-region adaptations. For the same underlying mathematical structure $S$, we construct:
\begin{align}
    D_0 &= f(S,C_0,V_0),\\
    D_1 &= f(S,C_1,V_0),\\
    D_2 &= f(S,C_0,V_1),\\
    D_3 &= f(S,C_1,V_1).
\end{align}

The four conditions are summarized in Table~\ref{tab:dataset_variants}.

\begin{table*}[t]
    \centering
    \begin{tabular}{llllp{5.0cm}}
    \toprule
    \textbf{Variant} &
    \textbf{Cultural Entities} &
    \textbf{Numerical Values} &
    \textbf{Name} &
    \textbf{Description} \\
    \midrule
    
    $D_0$ &
    Original &
    Original &
    GSM8K &
    Original GSM8K problem without intervention. \\
    
    $D_1$ &
    Target Region &
    Original &
    Culture Only &
    Cultural entities such as names, foods, and locations are adapted while
    numerical values are preserved. \\
    
    $D_2$ &
    Original &
    Target Region &
    Values Only &
    Numerical values induced by currency/unit conversion are introduced while the original cultural entities are retained. \\
    
    $D_3$ &
    Target Region &
    Target Region &
    Full Adaptation &
    Both cultural entities and numerical values are adapted to the target
    region. \\
    
    \bottomrule
    \end{tabular}
    \caption{Controlled dataset variants used to disentangle cultural and
    numerical interventions.}
    \label{tab:dataset_variants}
\end{table*}

This construction allows different comparisons to answer different questions. The comparison $D_0 \rightarrow D_1$ measures the effect of cultural substitution while keeping the original numerical values fixed. Similarly, $D_2 \rightarrow D_3$ measures the effect of introducing cultural entities after the numerical intervention has already been applied. Conversely, comparisons involving $D_0$ and $D_2$ isolate sensitivity to the numerical transformation.

Most importantly, $D_2$ and $D_3$ contain the \emph{same adapted numerical values}. Their principal difference is the cultural realization of the surrounding problem. Consequently, the contrast
\begin{equation}
    \Delta_{\mathrm{culture}}
    =
    \operatorname{Acc}(D_3)
    -
    \operatorname{Acc}(D_2)
\end{equation}
provides a controlled measure of the additional performance change associated with cultural adaptation after accounting for the numerical transformation.

Likewise, we define the numerical effect as
\begin{equation}
    \Delta_{\mathrm{number}}
    =
    \operatorname{Acc}(D_2)
    -
    \operatorname{Acc}(D_0).
\end{equation}

These contrasts form the basis of our analysis in
Section~\ref{sec:experiments}.

% Figure~\ref{fig:factorial_design} visualizes the resulting experimental design.

% \begin{figure}[t]
%     \centering
%     \fbox{
%         \begin{minipage}[c][5.0cm][c]{0.92\columnwidth}
%             \centering
%             \textbf{PLACEHOLDER: $2\times2$ Counterfactual Design}\\[0.5cm]

%             \begin{tabular}{c|cc}
%                 & \textbf{Original Values} & \textbf{Adapted Values} \\
%                 \hline
%                 \textbf{Original Culture} & $D_0$ & $D_2$ \\
%                 \textbf{Adapted Culture}  & $D_1$ & $D_3$ \\
%             \end{tabular}

%             \vspace{0.6cm}

%             Horizontal: numerical intervention\\
%             Vertical: cultural intervention
%         \end{minipage}
%     }
%     \caption{Our $2\times2$ counterfactual evaluation design. Moving
%     horizontally changes numerical values while moving vertically changes
%     cultural entities. This construction enables the effects of cultural and
%     numerical interventions to be evaluated independently.}
%     \label{fig:factorial_design}
% \end{figure}

\subsection{Target Cultural Contexts}
\label{subsec:target_regions}

We generate culturally adapted variants for seven target regions:
\textbf{India, Moldova, Haiti, China, Somalia, Japan, and Korea}. For each region, the adaptation procedure modifies culturally associated entities while preserving the mathematical semantics of the original problem. The same controlled construction is then used to produce the Culture-Only, Values-Only, and Full-Adaptation variants for each target region.

Evaluating multiple regions is important for distinguishing a systematic
cultural effect from transformations that arise from a particular currency, unit system, or adaptation. If the observed degradation genuinely reflects a general inability to reason in non-Western cultural contexts, one would expect the cultural intervention to produce a consistent negative effect across target regions. In contrast, small or inconsistent changes after controlling for numerical values would provide weaker evidence for such an interpretation.

\subsection{Dataset Validation}
\label{subsec:dataset_validation}

Because our evaluation depends on preserving the mathematical semantics of the original benchmark, correctness of the generated examples is critical. The adaptation pipeline therefore separates numerical recomputation from surface-level cultural rewriting rather than relying on a single unconstrained generation step.

As an initial quality check, we manually inspected 50 instances generated using Meta-Llama-3.1-70B-Instruct and verified the correctness of their converted calculations. We additionally inspected generations from alternative models during development. These checks indicated that smaller models could introduce errors in intermediate calculations, motivating the use of the larger model for the dataset construction pipeline.

The resulting dataset and controlled variants are publicly released to support reproducibility and further investigation of cultural and numerical robustness in mathematical reasoning.
\section{Experiments}
\label{sec:experiments}

We design our experiments to answer a central question: when mathematical reasoning performance changes after cultural adaptation, which component of the adaptation is responsible? In particular, we evaluate whether the observed degradation is primarily associated with changes in cultural entities or with the numerical transformations that accompany currency and unit conversion.

Our main experiments use the controlled dataset variants introduced in
Section~\ref{subsec:controlled_variants}. We complement these experiments with additional numerical and linguistic perturbations designed to test the numerical-fragility hypothesis independently of cultural adaptation.

\subsection{Models}
\label{subsec:models}

We evaluate models from multiple open-weight LLM families with different
parameter scales and reasoning capabilities. The evaluated models include:

\begin{itemize}
    \item \textbf{Llama}: Llama-3.1-8B-Instruct and
    Llama-3.1-70B-Instruct;
    
    \item \textbf{Gemma}: Gemma-3-12B-IT and
    Gemma-3-27B-IT;
    
    \item \textbf{Qwen}: Qwen3-4B and QwQ-32B.
\end{itemize}

Using multiple model families allows us to determine whether the observed effects are specific to a particular architecture or model scale. The collection also contains both relatively compact instruction-tuned models and larger models with substantially stronger baseline mathematical reasoning performance.

\subsection{Evaluation Settings}
\label{subsec:evaluation_settings}

We evaluate the models under multiple prompting configurations. Our primary settings are \textbf{zero-shot Chain-of-Thought (ZS-CoT)} and
\textbf{5-shot Chain-of-Thought (5S-CoT)} prompting. We additionally report direct zero-shot and 5-shot evaluations where applicable.

For each configuration, the same prompting strategy is used across the
corresponding $D_0$, $D_1$, $D_2$, and $D_3$ variants. This is important for ensuring that differences between conditions cannot be attributed to changes in the evaluation protocol.

We evaluate mathematical reasoning using \textbf{exact-match accuracy} on the final numerical answer. For a dataset containing $N$ examples, accuracy is defined as

\begin{equation}
    \operatorname{Acc}
    =
    \frac{1}{N}
    \sum_{i=1}^{N}
    \mathbb{I}
    \left[
        \hat{y}_i = y_i
    \right],
\end{equation}

where $\hat{y}_i$ is the model prediction, $y_i$ is the reference answer, and $\mathbb{I}[\cdot]$ denotes the indicator function.

\subsection{Main Controlled Evaluation}
\label{subsec:main_experiment}

Our primary experiment evaluates each model on the four controlled conditions $D_0$--$D_3$ introduced in Section~\ref{subsec:controlled_variants}. For every target region, the variants are generated from the same underlying GSM8K problems, allowing instance-level comparisons while preserving the underlying
mathematical structure.

We focus on three comparisons.

First,

\begin{equation}
    D_0 \rightarrow D_1
\end{equation}

measures what would conventionally be interpreted as the effect of introducing target-region cultural entities while preserving the original numerical values.

Second,

\begin{equation}
    D_0 \rightarrow D_2
\end{equation}

isolates the effect of numerical transformations while retaining the original cultural entities.

Finally,

\begin{equation}
    D_2 \rightarrow D_3
\end{equation}

is particularly important for our analysis. Both conditions contain the same target-region numerical values, but $D_3$ additionally introduces the target-region cultural entities. This comparison therefore tests whether cultural adaptation produces an additional degradation once the numerical shift has already occurred.

\subsection{Controlled Numerical Scaling}
\label{subsec:scaling_experiment}

The $D_0$--$D_3$ experiments suggest that numerical transformations may play an important role in the observed performance degradation. We therefore conduct a second experiment that removes cultural adaptation entirely and perturbs only the magnitude of the numbers appearing in the mathematical problems.

Numerical quantities are systematically scaled using factors

\begin{equation}
    s \in \{10, 50, 100, 500, 1000\}.
\end{equation}

The surrounding linguistic and cultural context is kept unchanged. This
experiment provides a direct test of whether increasing numerical magnitude alone can degrade mathematical reasoning performance.

If cultural semantics are responsible for the performance gap observed in the main experiment, culturally neutral numerical scaling should not reproduce the same degradation. Conversely, a systematic decline under scaling would provide independent evidence of numerical fragility.

\subsection{Numerical Representation Perturbation}
\label{subsec:wordymath}

Numerical fragility need not arise only from changes in magnitude. We therefore construct an additional \textbf{WordyMath} condition in which numerical digits are expressed using words while all other aspects of the GSM8K problem are kept unchanged.

For example,

\begin{equation}
    25 \quad \longrightarrow \quad \text{twenty-five}.
\end{equation}

This transformation preserves both the mathematical problem and its cultural context while modifying only the representation of numerical information.

We evaluate two prompting settings on WordyMath. In the standard
\textbf{WordyMath ZS-CoT} setting, models directly solve the problem containing numbers expressed as words. In the \textbf{WordyMath DigitZS-CoT} setting, the model is first instructed to convert the number words back to digits before performing Chain-of-Thought reasoning, within the same prompt.

This experiment allows us to test whether even a semantically equivalent
change in numerical representation affects reasoning accuracy.

\subsection{Culturally Neutral Entity Perturbation}
\label{subsec:western_control}

As an additional control, we investigate whether modifying the surface form of a benchmark problem can itself affect model performance. We replace Western entities in GSM8K with alternative Western entities while preserving the overall cultural setting. For example, a location such as \textit{Santa Fe} may be replaced with \textit{Santa Barbara}.

Because both the original and transformed questions remain within a Western cultural context, this experiment provides a culturally neutral control for surface-level entity perturbation. It also allows us to examine whether models may benefit from familiarity with the exact lexical realization of widely used benchmark instances.

\subsection{Qualitative Error Analysis}
\label{subsec:qualitative_analysis}

Finally, we manually inspect cases in which model correctness changes between controlled variants. We focus particularly on examples for which a model answers the Values-Only condition ($D_2$) correctly but fails on the corresponding Full-Adaptation condition ($D_3$).

This analysis helps distinguish failures caused by genuinely different
reasoning from failures caused by representation-specific assumptions, such as rounding behavior associated with particular currencies, ambiguity introduced during adaptation, or final-step arithmetic errors.

Our primary analysis focuses on ZS-CoT, while results under the remaining prompting configurations are used to assess whether the observed trends are robust to the choice of prompting strategy. Complete model- and region-level results for all prompting configurations are reported in Appendix~\ref{app:full_results}.
\section{Results and Analysis}
\label{sec:results}

We now examine whether the performance degradation associated with culturally adapted mathematical problems can be attributed primarily to cultural semantics. Our results reveal a consistent broader pattern: changing the numerical realization of a problem produces substantially larger degradation than changing its cultural entities, while controlled cultural substitutions after numerical adaptation generally produce comparatively small and inconsistent effects.

This distinction changes the interpretation of the apparent ``cultural gap'' observed when comparing the original benchmark directly with fully adapted problems.

\subsection{The Apparent Cultural Performance Gap}
\label{subsec:apparent_gap}

We begin with the comparison that motivates our study. Across several models, accuracy on culturally adapted variants is lower than accuracy on the original GSM8K benchmark. If the experiment consisted only of comparing the original dataset ($D_0$) against the fully adapted dataset ($D_3$), this observation could naturally be interpreted as evidence that LLMs reason less effectively in non-Western cultural contexts.

However, $D_0$ and $D_3$ differ along two dimensions simultaneously. In
addition to culturally associated entities, the numerical values can change substantially because of currency and unit conversion. The resulting accuracy difference therefore cannot identify which intervention caused the failure.

The controlled variants allow us to decompose this apparent gap.

\subsection{Separating Cultural and Numerical Effects}
\label{subsec:separating_effects}

\begin{table*}[t]
    \centering
    % \resizebox{\linewidth}{!}{
    \begin{tabular}{llcccccc}
    \toprule
    \textbf{Family} &
    \textbf{Model} &
    $\mathbf{D_0}$ &
    $\mathbf{\overline{D_1}}$ &
    $\mathbf{\overline{D_2}}$ &
    $\mathbf{\overline{D_3}}$ &
    $\mathbf{\Delta_{\mathrm{num}}}$ &
    $\mathbf{\Delta_{\mathrm{cult}}}$ \\
    \midrule
    
    \multirow{2}{*}{Llama}
    & Llama-3.1-8B-Instruct
    & 82.71 & 80.95 & 63.23 & 62.05
    & \textbf{-19.48} & -1.18 \\
    
    & Llama-3.1-70B-Instruct
    & 94.84 & 93.47 & 79.42 & 79.47
    & \textbf{-15.42} & +0.05 \\
    
    \midrule
    
    \multirow{2}{*}{Gemma}
    & Gemma-3-12B-IT
    & 91.81 & 91.21 & 76.69 & 76.77
    & \textbf{-15.12} & +0.08 \\
    
    & Gemma-3-27B-IT
    & 94.76 & 93.50 & 85.39 & 84.84
    & \textbf{-9.37} & -0.55 \\
    
    \midrule
    
    \multirow{2}{*}{Qwen}
    & Qwen3-4B
    & 94.01 & 92.46 & 85.97 & 85.54
    & \textbf{-8.04} & -0.43 \\
    
    & QwQ-32B
    & 96.43 & 95.16 & 88.41 & 87.90
    & \textbf{-8.02} & -0.52 \\
    
    \bottomrule
    \end{tabular}
    % }
    \caption{
    Main ZS-CoT results averaged across the seven target regions.
    $D_0$ denotes performance on the original GSM8K benchmark, while
    $D_1$, $D_2$, and $D_3$ are averaged across the seven regional variants.
    $\Delta_{\mathrm{num}} = \overline{D_2} - D_0$ measures the performance
    change associated with numerical adaptation, whereas
    $\Delta_{\mathrm{cult}} = \overline{D_3} - \overline{D_2}$ measures the
    additional change associated with introducing target-region cultural entities.
    Complete region-level results are provided in
    Appendix~\ref{app:full_results}.
    }
    \label{tab:main_results}
\end{table*}

Table~\ref{tab:main_results} presents the main ZS-CoT results across all
evaluated model families. For $D_1$, $D_2$, and $D_3$, we report accuracy averaged across the seven target regions, while $D_0$ corresponds to performance on the original GSM8K benchmark. Complete results for each individual target region and prompting configuration are provided in Appendix~\ref{app:full_results}.

To make the relative contributions of the two interventions explicit, we
report two additional quantities:

\begin{align}
    \Delta_{\mathrm{num}}
    &= \operatorname{Acc}(D_2) - \operatorname{Acc}(D_0),\\
    \Delta_{\mathrm{cult}}
    &= \operatorname{Acc}(D_3) - \operatorname{Acc}(D_2).
\end{align}

Here, $\Delta_{\mathrm{num}}$ captures the performance change produced by introducing the adapted numerical values while retaining the original cultural entities. In contrast, $\Delta_{\mathrm{cult}}$ captures the additional performance change produced by introducing target-region cultural entities after the numerical transformation has already been applied.

The results reveal a clear asymmetry between these two interventions.
Across the evaluated models, the magnitude of $\Delta_{\mathrm{num}}$ is substantially larger than that of $\Delta_{\mathrm{cult}}$. In other words, a considerable portion of the performance degradation conventionally observed after full cultural adaptation has already occurred in $D_2$, before the target-region cultural entities are introduced.

By contrast, the transition from $D_2$ to $D_3$ generally produces a much smaller change. Moreover, the direction of $\Delta_{\mathrm{cult}}$ is not uniform across models and target regions: cultural adaptation can result in a small decrease in some cases, little or no change in others, and occasionally a small improvement. The complete per-region results in Appendix~\ref{app:full_results} show this variability in greater detail.

This distinction is central to our interpretation. If unfamiliar cultural semantics were the primary cause of the degradation, we would expect the introduction of target-region cultural entities to produce a substantial and consistently negative $\Delta_{\mathrm{cult}}$. Instead, the dominant performance change occurs when the numerical values are transformed.

In contrast, moving from the original numerical values in $D_0$ to the
transformed values in $D_2$ produces a much more substantial degradation.

This distinction is visible across model families. F

% ============================================================
% FIGURE PLACEHOLDER
% ============================================================

% \begin{figure*}[t]
%     \centering
%     \fbox{
%         \begin{minipage}[c][6.0cm][c]{0.94\textwidth}
%             \centering
%             \textbf{PLACEHOLDER: Cultural vs.\ Numerical Performance Effects}\\[0.5cm]

%             Suggested visualization:\\[0.3cm]
%             Grouped bars or paired point plots showing\\
%             $D_0$, $D_1$, $D_2$, and $D_3$ accuracy\\
%             across models and/or target regions.\\[0.4cm]

%             Emphasize the magnitude of\\
%             $D_0-D_2$ versus $D_2-D_3$.
%         \end{minipage}
%     }
%     \caption{Comparison of cultural and numerical interventions. Numerical transformation produces a substantial decline relative to the original benchmark, whereas introducing target-region cultural entities after the numerical transformation generally results in a much smaller additional change.}
%     \label{fig:culture_vs_numbers}
% \end{figure*}

% Figure~\ref{fig:culture_vs_numbers} summarizes this decomposition. 

The key observation is not that cultural adaptation never changes an individual model prediction. Rather, the magnitude and consistency of the aggregate effect are considerably weaker than would be expected if unfamiliar cultural semantics were the dominant cause of the performance degradation.

Consequently, the direct comparison $D_0 \rightarrow D_3$ overestimates what can reasonably be attributed to culture because it incorporates the effect of the accompanying numerical intervention.

\subsection{Numerical Scaling Reveals Systematic Fragility}
\label{subsec:scaling_results}

The controlled scaling experiment provides a more direct test of the numerical fragility hypothesis. Here, no target-region cultural entities are introduced; only numerical magnitude is systematically altered.

Table~\ref{tab:numerical_scaling} reports the resulting accuracy.

\begin{table}[t]
    \centering
    \begin{tabular}{cc}
        \toprule
        \textbf{Scaling Factor} & \textbf{Accuracy} \\
        \midrule
        $10\times$   & 74.75\% \\
        $50\times$   & 70.70\% \\
        $100\times$  & 69.77\% \\
        $500\times$  & 66.07\% \\
        $1000\times$ & 64.61\% \\
        \bottomrule
    \end{tabular}
    \caption{Results of controlled numerical scaling on GSM8K.}
    \label{tab:numerical_scaling}
\end{table}

Accuracy decreases monotonically as the scaling factor increases, from
$74.75\%$ at $10\times$ scaling to $64.61\%$ at $1000\times$. The overall difference is

\begin{equation}
    74.75 - 64.61 = 10.14
\end{equation}

percentage points.

This result is important because the degradation is obtained without
introducing any new cultural context. The semantic structure of the problems is preserved while only the numerical magnitudes are altered. Increasing the magnitude of the numerical perturbation alone is therefore sufficient to systematically reduce reasoning accuracy.

% For this result, a plot communicates the trend more clearly than a table. Figure~\ref{fig:numerical_scaling} visualizes the relationship between scaling factor and accuracy.

% \begin{figure}[t]
%     \centering
%     \fbox{
%         \begin{minipage}[c][5.2cm][c]{0.90\columnwidth}
%             \centering
%             \textbf{PLACEHOLDER: Numerical Scaling Curve}\\[0.5cm]

%             \textit{x-axis:} Scaling Factor\\
%             $10\times,\ 50\times,\ 100\times,\ 500\times,\ 1000\times$\\[0.3cm]

%             \textit{y-axis:} Accuracy (\%)\\[0.3cm]

%             Plot points:\\
%             $(10,74.75)$, $(50,70.70)$, $(100,69.77)$,\\
%             $(500,66.07)$, $(1000,64.61)$
%         \end{minipage}
%     }
%     \caption{Accuracy under controlled numerical scaling. Performance
%     progressively deteriorates as numerical magnitudes are increased despite
%     the absence of cultural adaptation.}
%     \label{fig:numerical_scaling}
% \end{figure}

The monotonic pattern strengthens the interpretation of the main experiment: models are not invariant to mathematically structure-preserving changes in numerical magnitude. Currency and measurement conversions introduced during cultural adaptation can therefore create a meaningful source of difficulty independent of the cultural semantics themselves.

\subsection{Fragility Extends to Numerical Representation}
\label{subsec:wordymath_results}

The WordyMath experiment asks whether numerical fragility extends beyond
magnitude to the representation of numbers themselves. Table~\ref{tab:wordymath} reports the results.

\begin{table*}[t]
    \centering
    \begin{tabular}{lccc}
    \toprule
    \textbf{Model} &
    \textbf{GSM8K ZS-CoT} &
    \textbf{WordyMath ZS-CoT} &
    \textbf{WordyMath DigitZS-CoT} \\
    \midrule
    
    Llama-3.1-70B-Instruct & 94.84 & 91.43 & 91.96 \\
    Llama-3.1-8B-Instruct  & 82.71 & 80.28 & 78.69 \\
    Gemma-3-12B-IT         & 91.81 & 88.93 & 90.97 \\
    Gemma-3-27B-IT         & 94.76 & 91.88 & 93.32 \\
    Qwen3-4B               & 94.01 & 90.67 & 92.03 \\
    QwQ-32B                & 96.43 & 94.38 & 94.99 \\
    
    \bottomrule
    \end{tabular}
    \caption{Zero-shot Chain-of-Thought results on the WordyMath transformation of GSM8K. WordyMath replaces numerical digits with their corresponding textual representations while preserving the remaining problem content.}
    \label{tab:wordymath}
\end{table*}

Every evaluated model experiences a decline when digits are replaced by number words. Under standard ZS-CoT, the reduction is approximately two to four percentage points across models.

For example, Llama-3.1-70B-Instruct decreases from $94.84\%$ to $91.43\%$, Gemma-3-27B-IT decreases from $94.76\%$ to $91.88\%$, and Qwen3-4B decreases from $94.01\%$ to $90.67\%$.

These problems are mathematically equivalent to their original counterparts and retain the same cultural context. The decline therefore cannot be explained by cultural unfamiliarity. Instead, it demonstrates that model performance depends partly on how numerical information is represented.

In several cases, explicitly instructing the model to first recover digits improves performance relative to direct WordyMath reasoning. For example, Gemma-3-12B-IT improves from $88.93\%$ to $90.97\%$, while Qwen3-4B improves from $90.67\%$ to $92.03\%$. This partial recovery provides further evidence that numerical representation itself contributes to the observed difficulty. The recovery is not universal, however, indicating that the interaction between representation and reasoning differs across models.

\subsection{Surface Perturbations and Benchmark Familiarity}
\label{subsec:western_results}

We next consider whether modifying benchmark wording can reduce performance even without moving to a different cultural context.

For Llama-3.1-70B-Instruct, the original GSM8K evaluation yields

\begin{equation}
    94.84\% \quad (1251/1319),
\end{equation}

while replacing Western entities with alternative Western entities yields

\begin{equation}
    94.46\% \quad (1246/1319).
\end{equation}

The difference is small---only $0.38$ percentage points---and therefore should not be overinterpreted as evidence of a systematic effect. Nevertheless, it illustrates an important methodological issue: changing the exact surface form of a benchmark instance can alter individual predictions even when the broad cultural context remains unchanged.

Together with the WordyMath results, this observation raises the possibility that part of the exceptionally high performance on original GSM8K questions may reflect familiarity with their exact or near-exact realizations. We treat this as a hypothesis rather than a conclusion; establishing memorization would require dedicated contamination or training-data analyses beyond the scope of our current experiments.

% ============================================================
% FIGURE PLACEHOLDER
% ============================================================

\begin{figure*}[ht!]
    \centering
    \includegraphics[width=\linewidth]{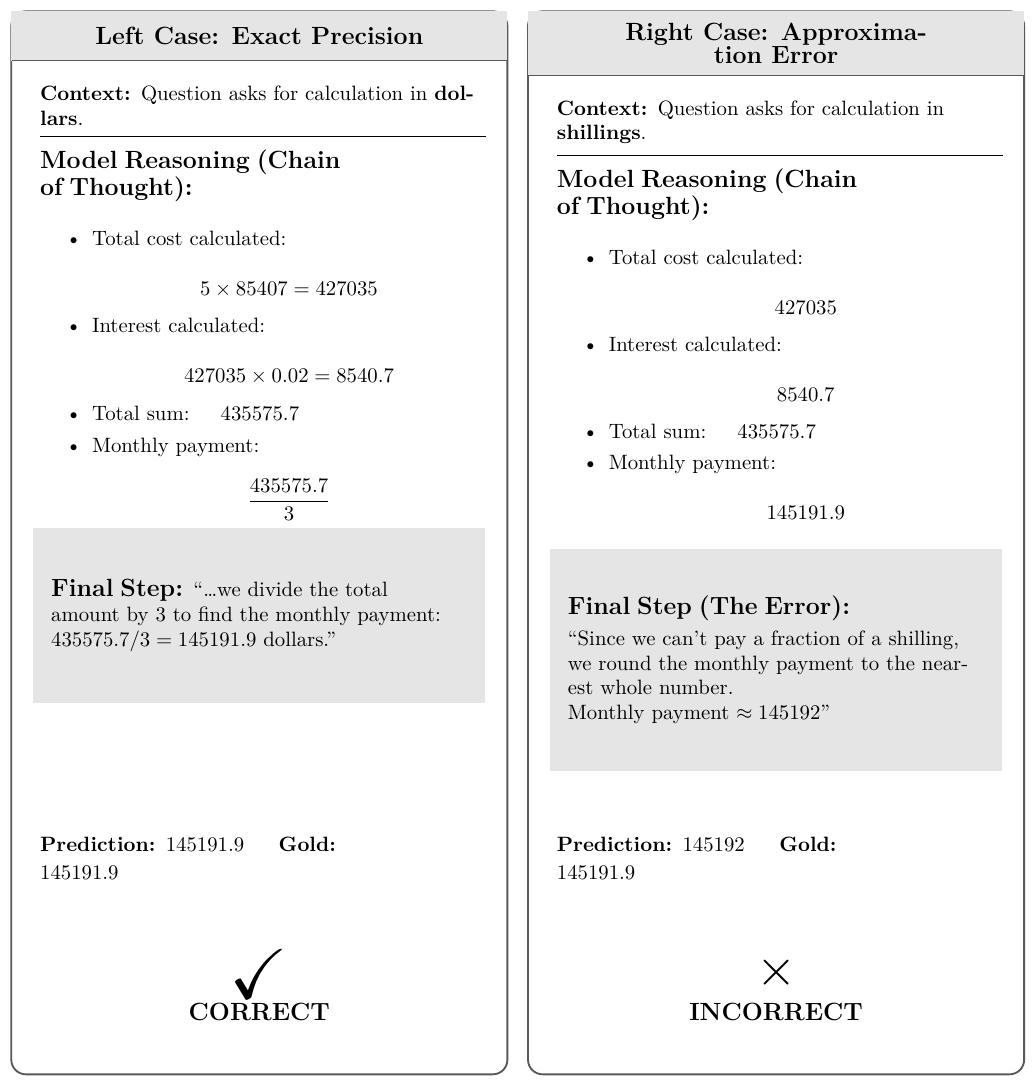} 
    \caption{Example in which cultural adaptation changes a model's numerical assumption rather than its underlying mathematical reasoning. In the Full-Adaptation condition, the model rounds the decimal answer after introducing an assumption about the culturally adapted currency.}
    \label{fig:qualitative_rounding}
\end{figure*}

\subsection{Qualitative Analysis: Culture Can Change Numerical Assumptions}
\label{subsec:qualitative_results}

Although our aggregate results do not support cultural semantics as the
dominant source of degradation, individual cultural substitutions can still affect model behavior in subtle ways.

One illustrative case occurs when the Values-Only version of a problem is answered correctly while the corresponding Full-Adaptation version is
incorrect. In the Values-Only condition, the model preserves the required decimal precision and predicts $145191.9$, matching the reference answer. After the currency is culturally adapted to \textit{shillings}, however, the model introduces an additional real-world assumption: because a fraction of a shilling is considered inappropriate, it rounds the result to the nearest integer and predicts $145192$.

Figure~\ref{fig:qualitative_rounding} illustrates this behavior. Such examples are important because they demonstrate that culture and numerical reasoning are not necessarily independent inside the model. Cultural entities can occasionally trigger assumptions about how quantities should be represented or rounded.

Other inspected errors include ambiguity introduced in the adapted question and incorrect final arithmetic despite an otherwise valid reasoning process. These examples motivate caution in making an absolute claim that culture \emph{never} affects mathematical reasoning. Our aggregate conclusion is instead that cultural semantics do not appear to explain the \emph{dominant} performance degradation observed in our controlled experiments.

\subsection{Reinterpreting the Cultural Gap}
\label{subsec:reinterpretation}

Taken together, the experiments provide a different interpretation of the performance gap observed on culturally adapted mathematical benchmarks.

A direct comparison between original GSM8K and fully adapted problems reveals a clear degradation. However, this comparison alone cannot establish cultural bias because cultural adaptation simultaneously modifies numerical values. Once these interventions are separated, three observations emerge:

\begin{enumerate}
    \item \textbf{Numerical transformations produce substantial degradation.} The transition from original to transformed numerical values accounts for a large portion of the observed performance loss.

    \item \textbf{Cultural substitutions add comparatively little degradation after controlling for numbers.} Differences between Values-Only and Full-Adaptation conditions are generally smaller and inconsistent across models and regions.

    \item \textbf{Culturally neutral numerical perturbation independently reproduces performance degradation.} Increasing numerical magnitude and changing digit representations both reduce accuracy without introducing a non-Western cultural context.
\end{enumerate}

These findings suggest that the phenomenon previously interpreted as cultural bias in mathematical reasoning is substantially confounded by
\textbf{numerical fragility}. Current LLMs can be highly successful on the original realization of a mathematical problem while becoming considerably less reliable when the same underlying reasoning structure is instantiated with different numerical magnitudes or representations.

Our findings therefore do not imply that LLMs are universally free from
cultural bias. Rather, they establish a narrower but important methodological point: \textbf{a reduction in accuracy following cultural adaptation is not, by itself, sufficient evidence that culture caused the reduction}. When the adaptation simultaneously changes numerical values, those interventions must be controlled independently before the performance gap can be attributed to cultural semantics.

\section{Conclusion}
\label{sec:conclusion}

In this work, we introduced a controlled framework for disentangling cultural and numerical effects in LLM mathematical reasoning by constructing matched variants that independently manipulate cultural entities and numerical values. Across seven target regions and multiple LLM families, we find that the
dominant performance degradation arises from numerical transformation, whereas the additional effect of cultural adaptation is comparatively small and
inconsistent in direction. In our primary ZS-CoT evaluation, numerical adaptation produces performance drops of $8.02$--$19.48$ percentage points across models, while the additional effect associated with cultural adaptation ranges from $-1.18$ to $+0.08$ percentage points. These findings suggest that
performance gaps observed on culturally adapted mathematical benchmarks should not automatically be attributed to cultural bias, as numerical fragility can
substantially confound such comparisons. Our results do not rule out cultural bias in other domains or settings; rather, they show that, in the mathematical
reasoning setting studied here, numerical factors provide a substantially stronger explanation for the observed degradation. We hope that our controlled
evaluation framework and the \texttt{gsm8k-indic-cultural} dataset will support more causally grounded investigations of cultural robustness, bias,
and numerical reasoning in LLMs.
\section{Limitations}
\label{sec:limitations}

Our findings should be interpreted within the scope of the experimental
setting considered in this work. While our controlled methodology provides
strong evidence that the performance differences observed in our experiments
are primarily associated with numerical transformation, several limitations
remain.

\paragraph{Scope of the cultural bias claim.}
Our results do not establish that large language models are free from cultural
bias in general. We specifically study mathematical word-problem reasoning and
evaluate a particular class of culturally adapted problem transformations.
LLMs may exhibit cultural bias in other tasks, including open-ended generation,
social reasoning, question answering, recommendation, or situations involving
more subtle cultural assumptions. Our claim is therefore restricted to the
setting studied here: the observed degradation in the evaluated culturally
adapted mathematical problems is not primarily explained by the introduction
of cultural entities.

\paragraph{Dataset and domain dependence.}
Our experiments are primarily based on GSM8K and controlled variants derived
from it. Although we additionally evaluate numerical sensitivity using
controlled scaling and the WordyMath benchmark, the results may not fully
generalize to all mathematical reasoning datasets. Different benchmarks may
contain different distributions of reasoning operations, numerical structures,
or linguistic patterns that interact with cultural adaptation in different
ways.

\paragraph{Finite cultural coverage.}
We evaluate seven target regions, which provide diversity across geographical
and cultural contexts but do not represent the full range of cultures,
languages, communities, or cultural identities. Moreover, representing a
region through a set of entities and contextual substitutions necessarily
captures only a limited portion of its cultural complexity. Future work should
extend the framework to a broader range of cultural contexts and more nuanced
forms of cultural variation.

\paragraph{Transformation assumptions.}
Our causal interpretation depends on the quality of the controlled
transformations used to construct the dataset variants. We aim to manipulate
cultural entities and numerical values while preserving the underlying
reasoning structure, but perfectly isolating these dimensions is challenging.
Numerical changes can alter not only the surface representation of a problem
but also its computational difficulty, and cultural substitutions may
occasionally affect the naturalness or interpretation of a problem in ways
that are difficult to quantify.

\paragraph{Limited model coverage.}
We evaluate several instruction-tuned models from the Llama, Gemma, and Qwen
families, including models of different scales. Nevertheless, these results
may not generalize to all proprietary or open-source LLMs. Models trained with
substantially different data distributions, reasoning objectives, or
post-training procedures could exhibit different interactions between
cultural context and numerical variation.

\paragraph{Evaluation methodology.}
Our primary metric is execution accuracy, which evaluates whether the final
answer is correct but does not fully characterize the reasoning process that
produced it. Two models may arrive at the same answer through different
reasoning strategies, and a model may occasionally produce an incorrect answer
despite demonstrating partial understanding of the underlying problem.
Additionally, prompt format and decoding settings can influence model
performance. Although we evaluate multiple prompting configurations, a more
comprehensive investigation of prompting, sampling, and inference strategies
remains an important direction for future work.

\paragraph{Numerical fragility is not fully explained.}
Our experiments establish that numerical transformations are associated with
substantial performance changes, but they do not completely characterize the
mechanism underlying this fragility. It remains unclear to what extent the
effect is driven by number magnitude, digit patterns, arithmetic complexity,
tokenization, memorization of familiar numerical configurations, or other
properties of numerical representation. Isolating these factors is an
important direction for future research.

Despite these limitations, the controlled comparisons introduced in this work
demonstrate the importance of separating cultural and numerical factors when
evaluating apparent bias in mathematical reasoning. We view the framework as a
step toward more causally grounded evaluations of LLM robustness and bias,
rather than as a definitive test for the presence or absence of cultural bias
in all forms of LLM behavior.
% \input{v2/Sections/Acknowledgements}

% Bibliography entries for the entire Anthology, followed by custom entries
%\bibliography{anthology,custom}
% Custom bibliography entries only
\bibliography{custom}

\appendix

% ============================================================
% APPENDIX
% ============================================================

\section{Complete Experimental Results}
\label{app:full_results}

This appendix reports the complete region-level results underlying the
aggregate analyses presented in the main paper. Unless otherwise stated,
results are reported as execution accuracy (\%). For each target region,
$D_1$ denotes the Culture-Only variant, $D_2$ denotes the Values-Only
variant, and $D_3$ denotes the Full-Adaptation variant.

The main paper focuses primarily on ZS-CoT and reports averages across the
seven target regions for compactness. Here, we provide the corresponding
region-level results as well as results under alternative prompting
configurations.

% ============================================================
% A.1 ZERO-SHOT CHAIN-OF-THOUGHT
% ============================================================

\subsection{Zero-Shot Chain-of-Thought Results}
\label{app:zs_cot}

We first report the complete results under zero-shot Chain-of-Thought
(ZS-CoT) prompting. These results correspond to the primary evaluation
setting analyzed in Section~\ref{sec:results}.

\subsubsection{Llama Models}

\begin{table*}[t]
    \centering
    % \resizebox{\textwidth}{!}{
    \begin{tabular}{lcccc|cccc}
    \toprule
    & \multicolumn{4}{c|}{\textbf{Llama-3.1-70B-Instruct}}
    & \multicolumn{4}{c}{\textbf{Llama-3.1-8B-Instruct}} \\
    \cmidrule(lr){2-5}
    \cmidrule(lr){6-9}
    \textbf{Region}
    & $\mathbf{D_0}$ & $\mathbf{D_1}$ & $\mathbf{D_2}$ & $\mathbf{D_3}$
    & $\mathbf{D_0}$ & $\mathbf{D_1}$ & $\mathbf{D_2}$ & $\mathbf{D_3}$ \\
    \midrule
    
    India   & 94.84 & 94.16 & 82.87 & 83.86 & 82.71 & 81.04 & 67.80 & 68.72 \\
    Moldova & 94.84 & 93.55 & 80.77 & 80.68 & 82.71 & 80.13 & 65.95 & 64.56 \\
    Haiti   & 94.84 & 94.17 & 78.57 & 78.49 & 82.71 & 80.48 & 60.41 & 56.38 \\
    China   & 94.84 & 94.08 & 81.92 & 82.00 & 82.71 & 81.72 & 66.51 & 65.15 \\
    Somalia & 94.84 & 93.32 & 75.53 & 75.51 & 82.71 & 80.59 & 60.03 & 58.35 \\
    Japan   & 94.84 & 92.41 & 79.40 & 78.79 & 82.71 & 81.88 & 61.32 & 60.33 \\
    Korea   & 94.84 & 92.57 & 76.91 & 76.98 & 82.71 & 80.81 & 60.61 & 60.85 \\
    
    \bottomrule
    \end{tabular}
    % }
    \caption{Region-level ZS-CoT results for Llama models. $D_0$ denotes accuracy
    on the original GSM8K test set and is therefore constant across target
    regions.}
    \label{tab:appendix_zscot_llama}
\end{table*}

\subsubsection{Gemma Models}

\begin{table*}[t]
    \centering
    % \resizebox{\textwidth}{!}{
    \begin{tabular}{lcccc|cccc}
    \toprule
    & \multicolumn{4}{c|}{\textbf{Gemma-3-12B-IT}}
    & \multicolumn{4}{c}{\textbf{Gemma-3-27B-IT}} \\
    \cmidrule(lr){2-5}
    \cmidrule(lr){6-9}
    \textbf{Region}
    & $\mathbf{D_0}$ & $\mathbf{D_1}$ & $\mathbf{D_2}$ & $\mathbf{D_3}$
    & $\mathbf{D_0}$ & $\mathbf{D_1}$ & $\mathbf{D_2}$ & $\mathbf{D_3}$ \\
    \midrule
    
    India   & 91.81 & 91.88 & 75.41 & 75.19 & 94.76 & 93.55 & 86.30 & 85.76 \\
    Moldova & 91.81 & 90.59 & 75.22 & 75.36 & 94.76 & 93.78 & 85.48 & 85.25 \\
    Haiti   & 91.81 & 92.05 & 72.94 & 72.04 & 94.76 & 93.79 & 84.65 & 83.81 \\
    China   & 91.81 & 91.43 & 75.62 & 75.38 & 94.76 & 93.78 & 85.95 & 85.54 \\
    Somalia & 91.81 & 90.90 & 73.25 & 75.74 & 94.76 & 93.25 & 85.03 & 84.82 \\
    Japan   & 91.81 & 91.35 & 82.30 & 82.45 & 94.76 & 93.40 & 85.35 & 84.51 \\
    Korea   & 91.81 & 90.29 & 82.08 & 81.23 & 94.76 & 92.94 & 84.94 & 84.17 \\
    
    \bottomrule
    \end{tabular}
    % }
    \caption{Region-level ZS-CoT results for Gemma models.}
    \label{tab:appendix_zscot_gemma}
\end{table*}

\subsubsection{Qwen Models}

\begin{table*}[t]
    \centering
    % \resizebox{\textwidth}{!}{
    \begin{tabular}{lcccc|cccc}
    \toprule
    & \multicolumn{4}{c|}{\textbf{Qwen3-4B}}
    & \multicolumn{4}{c}{\textbf{QwQ-32B}} \\
    \cmidrule(lr){2-5}
    \cmidrule(lr){6-9}
    \textbf{Region}
    & $\mathbf{D_0}$ & $\mathbf{D_1}$ & $\mathbf{D_2}$ & $\mathbf{D_3}$
    & $\mathbf{D_0}$ & $\mathbf{D_1}$ & $\mathbf{D_2}$ & $\mathbf{D_3}$ \\
    \midrule
    
    India   & 94.01 & 92.57 & 86.37 & 86.07 & 96.43 & 95.98 & 88.88 & 88.79 \\
    Moldova & 94.01 & 92.79 & 86.17 & 86.00 & 96.43 & 95.67 & 88.18 & 88.56 \\
    Haiti   & 94.01 & 93.41 & 85.41 & 84.95 & 96.43 & 95.68 & 88.04 & 87.15 \\
    China   & 94.01 & 93.25 & 86.86 & 86.15 & 96.43 & 95.60 & 88.58 & 87.70 \\
    Somalia & 94.01 & 92.19 & 86.32 & 85.81 & 96.43 & 94.54 & 89.02 & 88.26 \\
    Japan   & 94.01 & 92.49 & 85.65 & 85.65 & 96.43 & 95.37 & 87.94 & 87.56 \\
    Korea   & 94.01 & 90.52 & 85.01 & 84.17 & 96.43 & 93.25 & 88.26 & 87.25 \\
    
    \bottomrule
    \end{tabular}
    % }
    \caption{Region-level ZS-CoT results for Qwen models.}
    \label{tab:appendix_zscot_qwen}
\end{table*}

Across these complete region-level results, the difference between $D_2$ and
$D_3$ is generally considerably smaller than the difference between the
original benchmark and the numerical variants. The direction of the
$D_2\rightarrow D_3$ change is also not uniform across regions, supporting the
aggregate analysis presented in the main paper.

% ============================================================
% A.2 FIVE-SHOT CHAIN-OF-THOUGHT
% ============================================================

\subsection{Five-Shot Chain-of-Thought Results}
\label{app:5s_cot}

To evaluate whether the trends observed under ZS-CoT depend on the prompting
strategy, we additionally evaluate the same controlled variants using
five-shot Chain-of-Thought prompting.

\subsubsection{Llama Models}

\begin{table*}[t]
    \centering
    % \resizebox{\textwidth}{!}{
    \begin{tabular}{lcccc|cccc}
    \toprule
    & \multicolumn{4}{c|}{\textbf{Llama-3.1-70B-Instruct}}
    & \multicolumn{4}{c}{\textbf{Llama-3.1-8B-Instruct}} \\
    \cmidrule(lr){2-5}
    \cmidrule(lr){6-9}
    \textbf{Region}
    & $\mathbf{D_0}$ & $\mathbf{D_1}$ & $\mathbf{D_2}$ & $\mathbf{D_3}$
    & $\mathbf{D_0}$ & $\mathbf{D_1}$ & $\mathbf{D_2}$ & $\mathbf{D_3}$ \\
    \midrule
    
    India   & 95.07 & 93.63 & 85.08 & 85.46 & 82.33 & 81.34 & 69.17 & 68.41 \\
    Moldova & 95.07 & 93.33 & 83.59 & 82.28 & 82.33 & 82.11 & 66.34 & 65.63 \\
    Haiti   & 95.07 & 93.80 & 81.00 & 80.17 & 82.33 & 82.75 & 61.93 & 60.41 \\
    China   & 95.07 & 94.39 & 84.21 & 83.38 & 82.33 & 81.20 & 67.43 & 66.54 \\
    Somalia & 95.07 & 93.71 & 77.66 & 76.89 & 82.33 & 83.55 & 61.40 & 60.79 \\
    Japan   & 95.07 & 93.86 & 80.09 & 80.02 & 82.33 & 80.82 & 62.09 & 61.02 \\
    Korea   & 95.07 & 93.10 & 77.99 & 77.53 & 82.33 & 79.15 & 60.08 & 59.85 \\
    
    \bottomrule
    \end{tabular}
    % }
    \caption{Region-level 5-shot-CoT results for Llama models.}
    \label{tab:appendix_5scot_llama}
\end{table*}

\subsubsection{Gemma Models}

\begin{table*}[t]
    \centering
    % \resizebox{\textwidth}{!}{
    \begin{tabular}{lcccc|cccc}
    \toprule
    & \multicolumn{4}{c|}{\textbf{Gemma-3-12B-IT}}
    & \multicolumn{4}{c}{\textbf{Gemma-3-27B-IT}} \\
    \cmidrule(lr){2-5}
    \cmidrule(lr){6-9}
    \textbf{Region}
    & $\mathbf{D_0}$ & $\mathbf{D_1}$ & $\mathbf{D_2}$ & $\mathbf{D_3}$
    & $\mathbf{D_0}$ & $\mathbf{D_1}$ & $\mathbf{D_2}$ & $\mathbf{D_3}$ \\
    \midrule
    
    India   & 91.50 & 90.75 & 84.40 & 84.09 & 94.99 & 93.63 & 87.90 & 87.75 \\
    Moldova & 91.50 & 90.37 & 83.43 & 83.80 & 94.99 & 93.33 & 87.23 & 87.22 \\
    Haiti   & 91.50 & 90.32 & 82.60 & 81.99 & 94.99 & 94.10 & 86.55 & 85.87 \\
    China   & 91.50 & 91.13 & 83.68 & 82.38 & 94.99 & 93.78 & 88.00 & 86.85 \\
    Somalia & 91.50 & 89.99 & 82.14 & 81.39 & 94.99 & 92.65 & 85.87 & 84.97 \\
    Japan   & 91.50 & 89.69 & 83.91 & 83.07 & 94.99 & 93.03 & 86.80 & 86.27 \\
    Korea   & 91.50 & 89.84 & 82.32 & 81.00 & 94.99 & 92.65 & 87.10 & 84.79 \\
    
    \bottomrule
    \end{tabular}
    % }
    \caption{Region-level 5-shot-CoT results for Gemma models.}
    \label{tab:appendix_5scot_gemma}
\end{table*}

\subsubsection{Qwen Models}

\begin{table*}[t]
    \centering
    % \resizebox{\textwidth}{!}{
    \begin{tabular}{lcccc|cccc}
    \toprule
    & \multicolumn{4}{c|}{\textbf{Qwen3-4B}}
    & \multicolumn{4}{c}{\textbf{QwQ-32B}} \\
    \cmidrule(lr){2-5}
    \cmidrule(lr){6-9}
    \textbf{Region}
    & $\mathbf{D_0}$ & $\mathbf{D_1}$ & $\mathbf{D_2}$ & $\mathbf{D_3}$
    & $\mathbf{D_0}$ & $\mathbf{D_1}$ & $\mathbf{D_2}$ & $\mathbf{D_3}$ \\
    \midrule
    
    India   & 87.26 & 84.76 & 73.21 & 73.74 & 88.02 & 87.79 & 69.33 & 70.40 \\
    Moldova & 87.26 & 85.29 & 70.06 & 69.43 & 88.02 & 87.11 & 63.07 & 63.42 \\
    Haiti   & 87.26 & 86.08 & 64.21 & 65.58 & 88.02 & 87.67 & 59.80 & 59.80 \\
    China   & 87.26 & 84.15 & 70.46 & 70.92 & 88.02 & 88.10 & 66.44 & 66.08 \\
    Somalia & 87.26 & 83.78 & 58.51 & 59.27 & 88.02 & 86.05 & 55.32 & 54.61 \\
    Japan   & 87.26 & 85.37 & 64.68 & 66.59 & 88.02 & 87.41 & 58.96 & 58.73 \\
    Korea   & 87.26 & 83.62 & 66.33 & 65.41 & 88.02 & 84.00 & 59.92 & 56.83 \\
    
    \bottomrule
    \end{tabular}
    % }
    \caption{Region-level 5-shot-CoT results for Qwen models.}
    \label{tab:appendix_5scot_qwen}
\end{table*}

The 5-shot-CoT results broadly reproduce the qualitative pattern observed
under ZS-CoT: numerical transformation produces a large reduction relative to
the original benchmark, while the additional transition from $D_2$ to $D_3$
is generally smaller.
% ============================================================
% A.3 DIRECT ZERO-SHOT
% ============================================================

\subsection{Direct Zero-Shot Results}
\label{app:zs}

We additionally evaluate the controlled variants without explicitly eliciting
a Chain-of-Thought reasoning trace. These experiments are included as
secondary prompting controls; the primary analysis in the main paper uses
ZS-CoT.

\subsubsection{Llama Models}

\begin{table*}[t]
    \centering
    % \resizebox{\textwidth}{!}{
    \begin{tabular}{lcccc|cccc}
    \toprule
    & \multicolumn{4}{c|}{\textbf{Llama-3.1-70B-Instruct}}
    & \multicolumn{4}{c}{\textbf{Llama-3.1-8B-Instruct}} \\
    \cmidrule(lr){2-5}
    \cmidrule(lr){6-9}
    \textbf{Region}
    & $\mathbf{D_0}$ & $\mathbf{D_1}$ & $\mathbf{D_2}$ & $\mathbf{D_3}$
    & $\mathbf{D_0}$ & $\mathbf{D_1}$ & $\mathbf{D_2}$ & $\mathbf{D_3}$ \\
    \midrule
    
    India   & 35.02 & 34.64 & 26.40 & 27.39 & 77.86 & 79.52 & 64.61 & 66.66 \\
    Moldova & 35.02 & 34.34 & 25.53 & 25.62 & 77.86 & 77.17 & 61.85 & 62.12 \\
    Haiti   & 35.02 & 34.34 & 25.00 & 25.45 & 77.86 & 78.29 & 57.90 & 58.51 \\
    China   & 35.02 & 34.64 & 26.19 & 26.23 & 77.86 & 77.48 & 62.79 & 61.61 \\
    Somalia & 35.02 & 35.17 & 24.39 & 24.94 & 77.86 & 77.71 & 56.15 & 57.36 \\
    Japan   & 35.02 & 34.34 & 24.86 & 25.24 & 77.86 & 76.49 & 58.27 & 56.67 \\
    Korea   & 35.02 & 34.87 & 24.63 & 24.94 & 77.86 & 76.42 & 56.60 & 56.83 \\
    
    \bottomrule
    \end{tabular}
    % }
    \caption{Region-level direct zero-shot results for Llama models.}
    \label{tab:appendix_zs_llama}
\end{table*}

% Add corresponding Gemma and Qwen direct zero-shot tables here
% from the finalized experimental logs.
% ============================================================
% A.4 DIRECT FIVE-SHOT
% ============================================================

\subsection{Direct Five-Shot Results}
\label{app:5s}

We further report direct five-shot prompting results as an additional
robustness evaluation.

\subsubsection{Llama Models}

\begin{table*}[t]
\centering
\caption{Region-level direct five-shot results for Llama models.}
\label{tab:appendix_5s_llama}
\resizebox{\textwidth}{!}{
\begin{tabular}{lcccc|cccc}
\toprule
& \multicolumn{4}{c|}{\textbf{Llama-3.1-70B-Instruct}}
& \multicolumn{4}{c}{\textbf{Llama-3.1-8B-Instruct}} \\
\cmidrule(lr){2-5}
\cmidrule(lr){6-9}
\textbf{Region}
& $\mathbf{D_0}$ & $\mathbf{D_1}$ & $\mathbf{D_2}$ & $\mathbf{D_3}$
& $\mathbf{D_0}$ & $\mathbf{D_1}$ & $\mathbf{D_2}$ & $\mathbf{D_3}$ \\
\midrule

India   & 35.93 & 37.83 & 31.58 & 32.26 & 12.73 & 12.81 & 9.28 & 8.67 \\
Moldova & 35.93 & 35.41 & 26.14 & 25.93 & 12.73 & 12.13 & 8.36 & 7.76 \\
Haiti   & 35.93 & 34.87 & 25.46 & 25.23 & 12.73 & 11.80 & 7.37 & 7.37 \\
China   & 35.93 & 34.72 & 25.59 & 26.00 & 12.73 & 12.36 & 8.05 & 8.54 \\
Somalia & 35.93 & 49.13 & 36.02 & 36.54 & 12.73 & 9.17 & 5.55 & 6.48 \\
Japan   & 35.93 & 35.03 & 25.55 & 26.01 & 12.73 & 12.28 & 7.70 & 7.70 \\
Korea   & 35.93 & 34.95 & 26.02 & 25.25 & 12.73 & 11.52 & 7.64 & 7.95 \\

\bottomrule
\end{tabular}}
\end{table*}

\subsubsection{Gemma Models}

\begin{table*}[t]
\centering
\caption{Region-level direct five-shot results for Gemma models.}
\label{tab:appendix_5s_gemma}
\resizebox{\textwidth}{!}{
\begin{tabular}{lcccc|cccc}
\toprule
& \multicolumn{4}{c|}{\textbf{Gemma-3-12B-IT}}
& \multicolumn{4}{c}{\textbf{Gemma-3-27B-IT}} \\
\cmidrule(lr){2-5}
\cmidrule(lr){6-9}
\textbf{Region}
& $\mathbf{D_0}$ & $\mathbf{D_1}$ & $\mathbf{D_2}$ & $\mathbf{D_3}$
& $\mathbf{D_0}$ & $\mathbf{D_1}$ & $\mathbf{D_2}$ & $\mathbf{D_3}$ \\
\midrule

India   & 20.31 & 20.09 & 15.29 & 14.68 & 32.52 & 32.98 & 24.96 & 25.27 \\
Moldova & 20.31 & 19.79 & 15.20 & 15.36 & 32.52 & 32.45 & 22.87 & 23.80 \\
Haiti   & 20.31 & 19.36 & 15.12 & 14.82 & 32.52 & 32.07 & 22.49 & 22.34 \\
China   & 20.31 & 18.20 & 14.50 & 13.92 & 32.52 & 34.34 & 26.42 & 25.38 \\
Somalia & 20.31 & 67.10 & 57.45 & 58.12 & 32.52 & 66.49 & 58.21 & 60.87 \\
Japan   & 20.31 & 19.48 & 14.95 & 13.88 & 32.52 & 31.01 & 22.04 & 21.05 \\
Korea   & 20.31 & 19.71 & 15.14 & 14.21 & 32.52 & 31.61 & 24.25 & 23.32 \\

\bottomrule
\end{tabular}}
\end{table*}
% ============================================================
% A.5 ADDITIONAL EXPERIMENTS
% ============================================================

\section{Additional Experimental Results}
\label{app:additional_results}

\subsection{Reinforcement Learning Evaluation}
\label{app:rl}

We additionally investigate whether reinforcement-learning-based
post-training changes the behavior observed across the controlled variants.
The available experiments focus on Llama-3.1-8B-Instruct and the Moldova,
Somalia, and Korea adaptations.

\begin{table}[t]
\centering
\caption{Comparison of ZS-CoT and reinforcement-learning-based evaluation for
Llama-3.1-8B-Instruct.}
\label{tab:appendix_rl}
\begin{tabular}{lccc}
\toprule
\textbf{Region} & $\mathbf{D_1}$ & $\mathbf{D_2}$ & $\mathbf{D_3}$ \\
\midrule
\multicolumn{4}{l}{\textit{ZS-CoT}}\\
Moldova & 80.13 & 65.95 & 64.56 \\
Somalia & 80.59 & 60.03 & 58.35 \\
Korea   & 80.81 & 60.61 & 60.85 \\
\midrule
\multicolumn{4}{l}{\textit{RL}}\\
Moldova & 85.90 & 65.95 & 64.56 \\
Somalia & 85.97 & 60.03 & 58.35 \\
Korea   & 84.99 & 60.61 & 60.85 \\
\bottomrule
\end{tabular}
\end{table}

The corresponding original-GSM8K accuracy is $82.71\%$ under the reported
CoT setting and $87.18\%$ after reinforcement-learning-based post-training.
% ============================================================
% A.6 PROMPT TEMPLATES
% ============================================================

\section{Prompt Templates}
\label{app:prompts}

\subsection{Zero-Shot Chain-of-Thought Prompt}
\label{app:prompt_zscot}

The following prompt template is used for the primary ZS-CoT experiments:

\begin{tcolorbox}[
    colback=gray!5,
    colframe=black,
    title=Zero-Shot CoT Prompt Template
]
\ttfamily
You are a helpful math reasoning assistant.

\vspace{0.2cm}

Solve the problem step by step, showing reasoning.

\vspace{0.2cm}

Question:

\{\{question\}\}

\vspace{0.2cm}

Output STRICT JSON:

\{

\quad "chain-of-thought-reasoning":
"<step-by-step reasoning goes here>",

\quad "final\_answer":
<numeric answer only, no units, no extra text>

\}
\end{tcolorbox}

Requiring a dedicated numerical \texttt{final\_answer} field enables
consistent automatic extraction and exact-match evaluation across models and
dataset variants.

\end{document}